\documentclass[10pt,twocolumn,letterpaper]{article}

\usepackage{cvpr}              

\usepackage{graphicx}
\usepackage{amsmath}
\usepackage{amssymb}
\usepackage{booktabs}
\usepackage{multirow}
\usepackage{xcolor}%
\usepackage{color}
\usepackage{colortbl}
\usepackage[accsupp]{axessibility} 

\definecolor{cvprblue}{rgb}{0.21,0.49,0.74}
\usepackage[pagebackref,breaklinks,colorlinks,allcolors=cvprblue]{hyperref}

\def\paperID{46154} 
\def\confName{CVPR}
\def\confYear{2026}

\title{Uncertainty-Aware Modality Fusion for Unaligned RGB-T Salient Object Detection}

\author{
  Mianzhao Wang\textsuperscript{1,2,3}, 
  Fan Shi\textsuperscript{1,2,3,\thanks{Corresponding author.}}, 
  Xu Cheng\textsuperscript{1,2,3},
  Chen Jia\textsuperscript{1,2,3},
  Shengyong Chen\textsuperscript{1,2,3}
  \\
  \textsuperscript{1}School of Computer Science and Engineering, Tianjin University of Technology \\
  \textsuperscript{2}Engineering Research Center of Learning-Based Intelligent System (Ministry of Education) \\
  \textsuperscript{3}Key Laboratory of Computer Vision and System (Ministry of Education) \\
  {\tt\small 
  wmz@stud.tjut.edu.cn, 
  shifan@email.tjut.edu.cn,
  xu.cheng@ieee.org, } \\
  {\tt\small 
  jiachen@email.tjut.edu.cn,
  sy@ieee.org
  }
}

\begin{document}
\maketitle
\begin{abstract}
Unaligned RGB-T salient object detection (SOD) remains challenging due to severe cross-modal spatial discrepancies and unreliable feature fusion.
Existing methods often assume perfect alignment or rely on geometric registration, which is computationally demanding and sensitive to cross-modal inconsistencies.
To address these limitations, we propose an uncertainty-aware modality fusion network (UMFNet) that reformulates RGB-T SOD as an uncertainty-aware representation learning problem.
Specifically, the proposed uncertainty alignment module (UAM) models pixel-wise features as Gaussian latent distributions to estimate local uncertainty and identify cross-modal consistency regions within the feature space, thereby achieving implicit alignment without explicit registration.
Furthermore, the confidence-guided global modulation (CGM) mechanism leverages confidence maps derived from uncertainty estimation to adaptively regulate the fusion of RGB and thermal features, enhancing salient cues in reliable regions while suppressing noisy or inconsistent information.
Extensive experiments on five unaligned and three aligned RGB-T SOD benchmarks demonstrate that UMFNet achieves state-of-the-art performance across diverse alignment conditions. The code is available at \url{https://github.com/zitalk/UMFNet}.
\end{abstract}    
\section{Introduction}
\label{sec:intro}
Salient object detection (SOD) aims to automatically identify and segment the most visually significant objects from complex scenes \cite{2025TPAMI, luo2024vscode}, serving key roles in tasks like object tracking and scene understanding. While RGB-based methods perform well under good lighting, they often fail in challenging conditions such as low light or rain \cite{2025TIPSOD,TripleNetTIP}. In contrast, thermal infrared imaging is less affected by illumination and weather, offering more stable structural cues \cite{RGBTSODACMMM,TCSVTRGBTSOD}. Leveraging the complementary properties of RGB and thermal modalities, RGB-T SOD has gained growing attention for improving detection robustness and accuracy in complex environments \cite{TNNLSRGBTchen2024trans}.

\begin{figure}[t!]
	\centering
	\includegraphics[width=\linewidth]{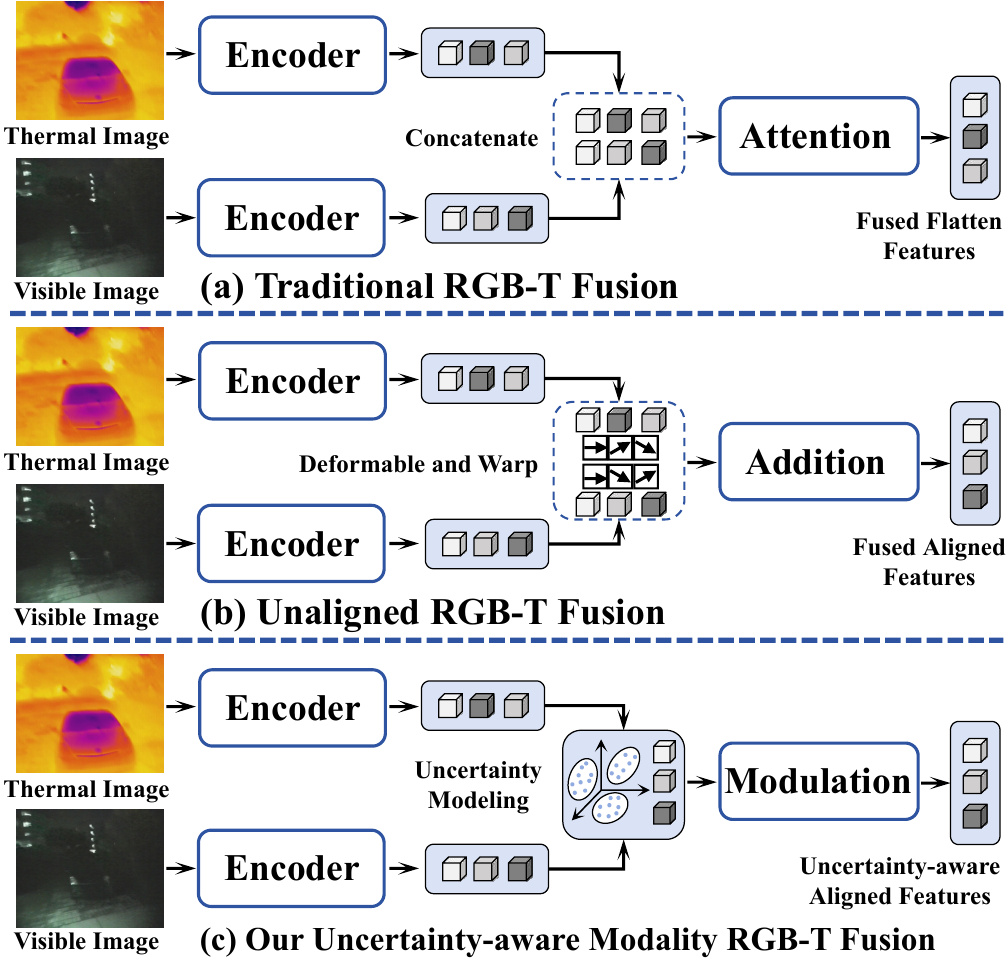}
	\caption{Pipelines of different Unaligned RGB-T fusion methods. (a) Traditional RGB-T Fusion. (b) Unaligned RGB-T Fusion. (c) Our Uncertainty-aware Modality RGB-T Fusion.
}
	\label{Figure0}
\end{figure}

Despite remarkable advances in RGB-T fusion methods, most existing methods rely on the idealized assumption that RGB and thermal images are perfectly spatially aligned \cite{he2025samba}, as shown in Fig.\ref{Figure0}(a). However, this assumption often breaks down in real-world applications due to differences in imaging mechanisms and sensor placement \cite{UAV_unaligened_sod}. As a result, RGB and thermal images frequently exhibit varying degrees of spatial misalignment \cite{PCNet}. Such cross-modal misalignment introduces significant discrepancies at the pixel level, leading to feature distortion and semantic inconsistency during feature fusion. These issues increase the risk of erroneous information integration and ultimately degrade detection performance \cite{wang2025unified}. Motivated by the limitations of existing methods under spatial misalignment, we focus on designing RGB-T SOD models capable of cross-modal fusion without relying on explicit registration.

To address cross-modal misalignment, most existing methods adopt explicit geometric registration strategies \cite{zhang2021weakly,tian2024cross}. 
For example, in RGB-T object detection, affine transformation prediction and deformable convolutions have been employed to achieve object-level alignment \cite{TSRA,UAV_unaligened_sod}, as shown in Fig.\ref{Figure0}(b). However, these methods are computationally intensive and highly sensitive to parallax, occlusion, and modality degradation, which often compromises robustness and generalization. 
To mitigate the reliance on precise geometric alignment, recent studies have investigated alternative mechanisms such as high-level semantic guidance \cite{COMO}, cross-modal attention \cite{CF-Deformable-DETR}, local window matching \cite{SACNet}, and graph-based structural constraints \cite{wang2025multimodal}. These methods help alleviate accumulated noise and feature distortions. Nonetheless, in pixel-level tasks such as SOD, especially under semantically ambiguous conditions, these methods remain insufficient in addressing cross-modal pixel-wise alignment.
\textbf{Therefore, achieving cross-modal pixel-wise consistency and learning robust aligned thermal representations without relying on explicit geometric registration has become a critical challenge in RGB-T SOD}.

After obtaining the aligned thermal features, existing methods typically enhance cross-modal complementarity by injecting them into RGB features through attention-based strategies \cite{tang2024divide}. 
However, due to the inherent differences in semantic distributions between RGB and thermal modalities, the spatial reliability of the aligned features remains significantly uneven \cite{wang2024weighted}. If such unreliable information is ignored during the fusion process, erroneous information from modality conflicts or low-quality regions may be introduced, leading to fusion bias and degradation of the discriminative capacity of the original RGB features \cite{zhou2025deformation}. These effects are particularly severe in unaligned scenes, where the semantic gap between the two modalities tends to widen \cite{chen2025real}. In such cases, conventional attention-based strategies not only struggle to identify unreliable information within the thermal features but also fail to effectively exploit the complementary strengths of RGB and thermal data. \textbf{Thus, dynamically evaluating the local reliability of aligned thermal features during the fusion stage, while effectively suppressing unreliable noise, has emerged as the second key challenge in RGB-T SOD.}

In this paper, we propose the uncertainty-aware modality fusion network (UMFNet) to address the aforementioned challenges of cross-modal unaligned fusion. In contrast to methods that rely on explicit geometric registration, UMFNet formulates cross-modal alignment as an uncertainty-aware representation learning problem within the feature distribution space.
Specifically, we design an uncertainty alignment module (UAM) that models pixel-wise uncertainty by reconstructing modality-specific features as Gaussian latent distributions. This strategy enables the learning of robust local feature representations within each modality, while leveraging the latent distribution space to capture cross-modal consistency.
Furthermore, we introduce a confidence-guided global modulation (CGM) mechanism, where confidence maps derived from uncertainty estimation serve as gating signals to adaptively regulate the integration of aligned infrared features into RGB representations. This mechanism facilitates globally reliable fusion by attenuating the influence of uncertain regions, thereby suppressing noise and enhancing the stability and accuracy of saliency prediction.
Extensive experiments demonstrate that UMFNet achieves state-of-the-art performance on both aligned and unaligned datasets, thus validating both its effectiveness and robustness.
Our main contributions are:
\begin{itemize}
	\item We introduce UMFNet that reformulates unaligned RGB-T fusion via feature-space uncertainty modeling. Within UMFNet, the proposed UAM module models pixel-wise features as Gaussian latent distributions, allowing for the discovery of local cross-modal consistency and enabling robust alignment without explicit registration.
	\item To enhance the reliability of cross-modal fusion, we propose the CGM module that leverages pixel-wise confidence maps generated by UAM to adaptively regulate RGB and thermal feature fusion, strengthening saliency representation in high-confidence regions while suppressing unreliable information in low-confidence regions.
	\item Extensive experiments on five unaligned and three aligned RGB-T saliency detection datasets demonstrate that UAMF effectively handles cross-modal misalignment while maintaining strong performance under ideal registration, confirming its robustness and generalization across varying alignment conditions.
\end{itemize}

\section{Related Work}
\label{sec:related}
\subsection{RGB-T Salient Object Detection}
RGB-T SOD leverages the complementary properties of visible and thermal infrared modalities to enhance object localization under challenging conditions \cite{MIDD}. By fusing heterogeneous cross-modal cues, these methods offer robust performance against illumination variations and texture deficiencies, facilitating effective perception in nighttime and degraded environments \cite{CSRNet}. With the advancement of deep learning, CNN-based dual-stream architectures have become the standard \cite{CGFNet,OSRNet,PPM}, with cross-modal interaction evolving from late fusion to more sophisticated intermediate strategies \cite{TNet}. To further refine saliency representation, attention mechanisms are widely integrated across spatial and channel dimensions \cite{LSNet,MCFNet}. More recently, Transformer-based models have been introduced to RGB-T SOD to exploit their superior global dependency modeling \cite{SwinNet,LAFB}. For instance, HRTransNet \cite{HRTransNet} combines attention-based modality injection with dual-path refinement to achieve high-quality multi-resolution fusion. Despite these developments, most existing methods operate under the assumption of spatially aligned inputs, which constrains their practical applicability. To bridge this gap, our work targets unaligned RGB-T salient object detection and proposes a framework specifically designed to maintain robustness under spatial misalignment.

\subsection{Unaligned Multi-modal Fusion}
In real-world scenarios, such as UAV-based systems, RGB and thermal images often exhibit spatial misalignment due to inherent sensor discrepancies \cite{UAVAlignment, COMO}. This misalignment hinders effective feature fusion and significantly degrades detection and segmentation performance. To address this, specialized fusion strategies have been developed for unaligned cross-modal settings \cite{TSRA, AMNet}. In object detection, Fu et al. \cite{CF-Deformable-DETR} mitigate reliance on image-level registration by dynamically aggregating keypoints in the feature space via deformable attention. Within the context of salient object detection, Lyu et al. \cite{UAV_unaligened_sod} integrate contrastive learning with frequency-domain modeling to enhance alignment using FFT-based operations. Wang et al. \cite{SACNet} employ asymmetric window partitioning to establish correspondences, leveraging deformable convolutions for fine-grained refinement. Building upon this, PCNet \cite{PCNet} introduces a semantic-guided alignment scheme that prioritizes target regions to effectively suppress background noise. Despite these advances, most existing methods rely on deep learning-based geometric registration, which often lacks robustness and generalizability in complex scenarios. To overcome these limitations, we reformulate unaligned RGB-T SOD as a problem of uncertainty-aware representation learning in the feature space.

\section{The Proposed Method}
\subsection{Overview}
\begin{figure*}[t!]
	\centering
	\includegraphics[width=\linewidth]{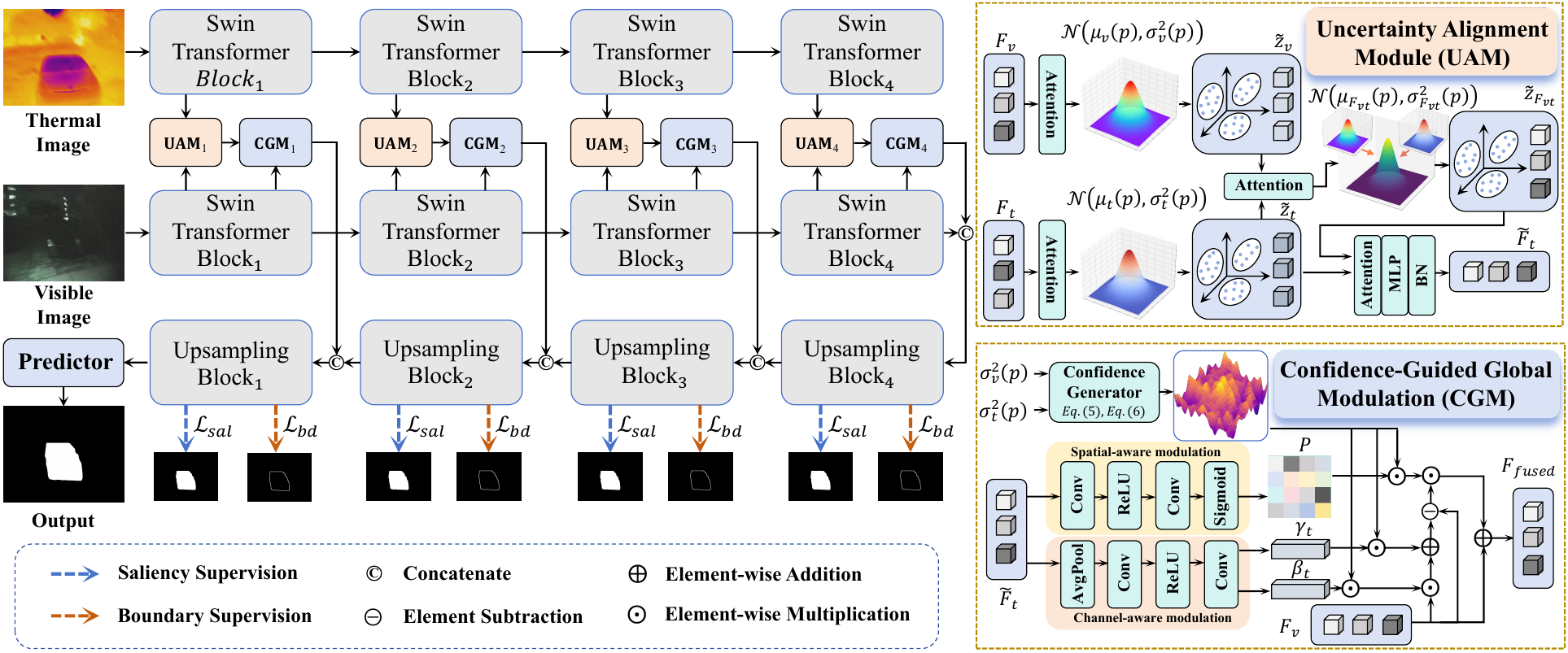}
	\caption{Overview of the proposed UMFNet framework. The encoder–decoder network performs RGB–T feature fusion for salient object segmentation. Unaligned visible and thermal image pairs are used as inputs. The encoder integrates the baseline backbone with UAM and CGM for feature fusion. Multi-scale intermediate supervision with saliency and boundary losses refines object localization and boundaries.}
	\label{framework}
\end{figure*}

To address the unaligned RGB-T SOD, we propose the uncertainty-aware modality fusion network (UMFNet). As illustrated in Fig.\ref{framework}, UMFNet takes RGB and thermal infrared images as input and extracts multi-scale features using two parallel Swin Transformer backbones.
In the cross-modal alignment stage, we propose the uncertainty alignment module (UAM) to address structural discrepancies between the visible and thermal modalities. UAM projects the original visible and thermal features into latent Gaussian representations with pixel-wise uncertainty, enabling continuous spatial modeling within each modality through reparameterization-based sampling. This probabilistic representation facilitates the discovery of semantically consistent regions across modalities without relying on explicit registration, resulting in aligned thermal features.
Building on this, we further introduce the confidence-guided global modulation (CGM) module, which leverages the variance estimates from UAM to generate a confidence map. This map guides the fusion of visible and aligned thermal features through both spatial and channel-wise modulation, effectively enhancing the adaptability of feature fusion.
Finally, the fused multi-scale features are progressively upsampled in the decoder, and saliency and boundary maps are predicted in parallel at multiple resolutions.

\subsection{Uncertainty Alignment Module}
In RGB-T salient object detection, visible images offer rich textures, while thermal images emphasize structural cues under low-light or occluded conditions \cite{2025TIPSOD}. However, due to modality differences, salient objects often exhibit spatial shifts and semantic inconsistency, which can impair fusion and introduce false responses in complex scenes \cite{PCNet,DCNet}. To mitigate the above issue, we propose the uncertainty alignment module (UAM), which encodes each modality’s deterministic features as pixel-wise latent Gaussians with learnable uncertainty. This representation forms a locally continuous latent space within each modality, enabling the discovery of cross-modal consistency regions.

Specifically, given the visible features $F_v \in \mathbb{R}^{C \times H \times W}$ and thermal features $F_t \in \mathbb{R}^{C \times H \times W}$ extracted from the backbone, we construct a pixel-wise latent Gaussian distribution for each modality $M \in \{ {\mathrm{F_v}, \mathrm{F_t} } \}$, facilitating intra-modal structure estimation and uncertainty modeling. The Gaussian distribution is defined as follows:
\begin{equation}
    z_{M}(p) \sim \mathcal{N}\left(\mu_M(p), \sigma_M^2(p)\right) \quad
\end{equation}
Here, $\mu_M(p)$ denotes the mean, representing the estimated feature value of modality $M$ at pixel location $p$, which inherits the semantic information from the original features. $\sigma_M^2(p)$ denotes the variance, reflecting the uncertainty of the estimation. Both parameters are adaptively learned from each modality via a lightweight attention mechanism.
In contrast to conventional fusion strategies such as element-wise addition, the proposed distribution-based method does not assume strict spatial alignment between modalities. Instead, it constructs a locally continuous latent feature space within each modality. Although pixels across modalities may be spatially misaligned, their corresponding latent Gaussian distributions can exhibit overlapping regions in the feature space. This enables the model to establish implicit alignment by leveraging local regions with high semantic and structural consistency.

Then, to obtain latent representations suitable for downstream interaction, we sample from the distribution using the reparameterization trick:
\begin{equation}
\tilde{z}_M(p) = \mu_M(p) + \sigma_M(p) \odot \varepsilon(p), \quad \varepsilon(p) \sim \mathcal{N}(0, I)
\end{equation}
The sampled feature $\tilde{z}_M$ preserves the structural information of the original representation and enables more reliable estimation in complex regions.
Moreover, to curb overconfident activations that lead to alignment drift, the following KL divergence regularization term is incorporated to constrain the modality-specific latent distributions:
\begin{equation}
D_{\mathrm{KL}}
= \frac{1}{2} \left(\sigma_M^2 + \mu_M^2 - 1 - \log \sigma_M^2\right)
\end{equation}
Here, $\mu_M$ and $\sigma_M^2$ denote the mean and variance of the pixel-wise Gaussian distribution learned for modality $M$. This term measures the divergence between the current latent distribution and the standard normal distribution $\mathcal{N}(0,1)$. We compute the average KL divergence across all pixel locations to obtain the modality-level regularization loss $\overline{D}_{\mathrm{KL}}^M$, which helps suppress unstable activations in low-confidence regions during training.

Subsequently, to further establish structural alignment between modalities, we construct a conditionally fused distribution based on $\tilde{z}_{F_v}$ and $\tilde{z}_{F_t}$:
\begin{equation}
z_{F_{vt}} \sim \mathcal{N}(\mu_{F_{vt}}, \sigma_{F_{vt}}^2), \quad
\tilde{z}_{F_{vt}} = \mu_{F_{vt}} + \sigma_{F_{vt}} \odot \varepsilon
\end{equation}
Here, $\mu_{F_{vt}}(p)$ and $\sigma_{F_{vt}}^2(p)$ are jointly inferred from the latent representations $\tilde{z}_{F_v}$ and $\tilde{z}_{F_t}$ using a lightweight attention network. Unlike $\tilde{z}_{F_v}$ and $\tilde{z}_{F_t}$, which capture intra-modal structural estimations, $\tilde{z}_{F_{vt}}$ reflects the underlying alignment between modalities. Although the original features are spatially misaligned, $\tilde{z}_{F_{vt}}$ enables semantic alignment by identifying overlapping regions in the latent Gaussian spaces of both modalities.

Finally, we feed the latent representation $\tilde{z}_{F_t}$ of the infrared modality and its corresponding cross-modal consistency representation $\tilde{z}_{F_{vt}}$ into a mapping function to generate the aligned feature map $\tilde{F}_t$.
In this way, the UAM module transforms modality alignment from traditional pixel-level spatial registration to probabilistic alignment in the latent space, effectively alleviating the challenges caused by geometric discrepancies and modality heterogeneity.

\subsection{Confidence-Guided Global Modulation}
Although the aligned infrared feature $\tilde{F}_t$ is obtained, its effective fusion with RGB features remains challenging \cite{TCSVTRGBTSOD}. Existing attention-based methods often ignore the spatially varying reliability of infrared data, leading to noise in regions of modality conflict or degradation \cite{CF-Deformable-DETR}. To mitigate this, we introduce a confidence-guided global modulation (CGM) module, which uses the pixel-wise variance $\sigma_M^2(p)$ from UAM as an uncertainty prior to generate a confidence map that adaptively gates the fusion process.

Specifically, based on the variance $\sigma_M^2(p)$ from the UAM module, we generate a confidence map $\mathrm{Conf}(p)$ to dynamically assess the structural reliability across spatial locations and modulate the injection strength of the infrared features $F^{\mathrm{align}}$ during fusion. It is defined as:
\begin{equation}
\mathrm{Conf}(p) = \sigma\left( \frac{1}{T}{h\left( [\mathrm{InvU}_{F_v}(p), \mathrm{InvU}_{F_t}(p)] \right)} \right)
\end{equation}
Here, $\mathrm{InvU}_{F_v}(p)$ and $\mathrm{InvU}_{F_t}(p)$ are feature reliability maps from visible and infrared modalities, indicating the confidence of each pixel. $h(\cdot)$ is a lightweight pixel-wise convolution modeling their fusion. $T$ is a learnable scaling factor, and $\sigma(\cdot)$ is the Sigmoid function that normalizes the output to $[0,1]$, yielding the final confidence map $\mathrm{Conf}(p)$. This confidence map adaptively models the reliability differences across modalities after alignment, suppressing noise from unreliable regions. To compute $\mathrm{InvU}_M(p)$, we apply a Softplus smoothing followed by an exponential transformation to the log-variance $\log \sigma_M^2(p)$ of each modality. It is defined as:
\begin{equation}
\mathrm{InvU}_M(p)^{-1} = {\frac{1}{C} \sum_{c=1}^{C} \exp\left( \text{s}(\log \sigma^2_{M,c}(p)) \right) + \epsilon}
\end{equation}
Here, $C$ denotes the number of channels, and $\epsilon > 0$ is a small constant for numerical stability. A higher value of $\mathrm{InvU}_M(p)$ indicates greater confidence in the feature estimation of modality $M$ at location $p$.

Then, the confidence map $\mathrm{Conf}(p)$ serves as a modulation gate to guide the reliable fusion of infrared and RGB features. 
Specifically, a channel-wise scaling factor $\boldsymbol{\gamma}_t$ and bias $\boldsymbol{\beta}_t$ are generated via global average pooling and nonlinear transformation from the aligned infrared feature $\tilde{F}_t$. The confidence map $\mathrm{C}(p)$ is then broadcast along the channel dimension and combined with $\boldsymbol{\gamma}_t$ and $\boldsymbol{\beta}_t$ to perform channel-aware modulation.
\begin{equation}
F_m = ( \boldsymbol{\gamma}_t  \cdot F_v + \boldsymbol{\beta}_t ) \cdot \mathrm{Conf}
\end{equation}
Here, $F_m$ denotes the channel-modulated feature representation.
To further control the spatial-aware modulation, we predict a spatial prior map $P_t$ from $\tilde{F}_t$ , which indicates regions more suitable for feature enhancement. This prior is element-wise multiplied with the confidence map to produce a fusion mask $\tilde{P}_t = P_t \cdot \mathrm{Conf}$, effectively suppressing the risk of incorrect injection in unreliable areas.

Finally, we compute the difference between the channel-modulated features $F_m$ and the visible features $F_v$ as a residual signal, which is then multiplied by $\tilde{P}_t$ to perform spatial modulation. 
The final fused output is formulated as:
\begin{equation}
F_{fused} = F_v + \tilde{P}_t \cdot (F_m - F_v)
\end{equation}
This design provides both flexibility and numerical stability by adaptively adjusting fusion strength. When confidence is low, unreliable infrared features are effectively suppressed, preventing noisy information from propagating through the network. In summary, CGM performs confidence-guided fusion by combining channel modulation and spatial gating, enabling robust and adaptive integration of infrared cues while enhancing salient region representation.

\subsection{Loss Function}

To achieve joint optimization of structural modeling, cross-modal alignment and semantic fusion in RGB-T salient object detection, we construct a unified multi-task loss framework. This framework consists of three main objectives including saliency supervision, boundary modeling and latent distribution regularization.
In the saliency branch, binary cross-entropy loss is applied to the four multi-scale predictions from the decoder and the final fused output.
In the boundary branch, considering the frequent edge ambiguity in real-world scenarios, we adopt a combination of standard BCE loss \cite{su2019selectivity}, Dice loss and a tolerant Dice loss \cite{CGFNet}. The tolerant Dice loss applies max pooling to the ground-truth boundary map to relax strict pixel-wise alignment constraints.
In the regularization branch, we incorporate the regularization from the UAM module into the overall optimization objective to enforce the stability of the latent distributions and suppress over-activation in low-confidence regions.
The overall loss function is defined as:
\begin{equation}
\mathcal{L}_{\mathrm{total}} = \lambda_1 \cdot \mathcal{L}_{\mathrm{sal}} +  
\lambda_2 \cdot \mathcal{L}_{\mathrm{bd}} + 
\lambda_3 \cdot \left( \overline{D}_{\mathrm{KL}}^{F_v} + \overline{D}_{\mathrm{KL}}^{F_t} \right)
\end{equation}
where $\mathcal{L}{\mathrm{sal}}$ denotes the supervision loss for the final saliency map. $\mathcal{L}{\mathrm{bd}}$ corresponds to the compound boundary loss in the boundary branch. $ \overline{D}_{\mathrm{KL}}^{F_v}$ and $\overline{D}_{\mathrm{KL}}^{F_t}$ are the KL divergence regularization terms in the proposed UAM, respectively. $\lambda_1$ to $\lambda_3$ are weighting factors balancing the contributions of each sub-task during training.

\section{Experiment}
\subsection{Implementation Details}

\noindent\textbf{Datasets.}
We evaluate our method on both unaligned and aligned RGB-T datasets. UVT20K \cite{PCNet} is a large-scale unaligned dataset containing 20,000 training pairs and 20,000 test pairs. Additional unaligned test sets include UVT2000 \cite{SACNet}, un-VT821 \cite{DCNet}, un-VT1000 \cite{DCNet}, and un-VT5000 \cite{DCNet}. For aligned data, VT5000 \cite{VT5000} provides training and test splits, and VT821 \cite{VT821} and VT1000 \cite{VT1000} are test sets.

\begin{table*}
\centering
\caption{Quantitative comparisons on two unaligned and three weakly aligned datasets. The best results are marked in bold.}
\label{table_1}
\resizebox{0.98\linewidth}{!}{
\begin{tabular}{c|c|ccc|ccc|ccc|ccc|ccc}
\toprule[1.3pt]
\multirow{2}{*}{Method} & \multirow{2}{*}{Source} & \multicolumn{3}{c|}{UVT20K \cite{PCNet}} & \multicolumn{3}{c|}{UVT2000 \cite{SACNet}} & \multicolumn{3}{c|}{un-VT5000 \cite{DCNet}} & \multicolumn{3}{c|}{un-VT1000 \cite{DCNet}} & \multicolumn{3}{c}{un-VT821 \cite{DCNet}} \\ \cmidrule(r){3-5} \cmidrule(r){6-8} \cmidrule(r){9-11} \cmidrule(r){12-14} \cmidrule(r){15-17}
                        &                         & $S_{\alpha} \uparrow $ &$E_{S} \uparrow $ &$F_{\beta}^{w} \uparrow $ & $S_{\alpha} \uparrow $ &$E_{S} \uparrow $ &$F_{\beta}^{w} \uparrow $         & $S_{\alpha} \uparrow $ &$E_{S} \uparrow $ &$F_{\beta}^{w} \uparrow $         & $S_{\alpha} \uparrow $ &$E_{S} \uparrow $ &$F_{\beta}^{w} \uparrow $         & $S_{\alpha} \uparrow $ &$E_{S} \uparrow $ &$F_{\beta}^{w} \uparrow $        \\ \midrule
MIDD \cite{MIDD}        & TIP21                   & 0.836   & 0.838   & 0.715  & 0.778   & 0.768   & 0.553   & 0.830    & 0.845    & 0.720   & 0.893    & 0.909    & 0.834   & 0.843    & 0.848   & 0.740   \\
CGFNet \cite{CGFNet}    & TCSVT21                 & 0.830   & 0.827   & 0.689  & 0.764   & 0.749   & 0.520   & 0.833    & 0.843    & 0.703   & 0.894    & 0.908    & 0.826   & 0.837    & 0.841   & 0.724   \\
SwinNet  \cite{SwinNet} & TCSVT21                 & 0.841   & 0.887   & 0.728  & 0.790   & 0.821   & 0.591   & 0.837    & 0.901    & 0.744   & 0.892    & 0.938    & 0.839   & 0.854    & 0.906   & 0.768   \\
TNet \cite{TNet}        & TMM22                   & 0.856   & 0.884   & 0.769  & 0.792   & 0.806   & 0.610   & 0.858    & 0.902    & 0.784   & 0.904    & 0.936    & 0.863   & 0.876    & 0.909   & 0.809   \\
DCNet \cite{DCNet}      & TIP22                   & 0.809   & 0.842   & 0.715  & 0.767   & 0.800   & 0.588   & 0.812    & 0.861    & 0.737   & 0.876    & 0.911    & 0.839   & 0.817    & 0.858   & 0.738   \\
HRTrans \cite{HRTransNet} & TCSVT22               & 0.852   & 0.870   & 0.724  & 0.758   & 0.753   & 0.529   & 0.872    & 0.903    & 0.767   & 0.916    & 0.939    & 0.853   & 0.873    & 0.891   & 0.775   \\
MCFNet \cite{MCFNet}    & AI23                    & 0.842   & 0.866   & 0.757  & 0.774   & 0.786   & 0.593   & 0.836    & 0.873    & 0.761   & 0.895    & 0.928    & 0.857   & 0.850    & 0.882   & 0.780   \\
LSNet \cite{LSNet}      & TIP23                   & 0.835   & 0.857   & 0.700  & 0.763   & 0.762   & 0.530   & 0.847    & 0.889    & 0.745   & 0.897    & 0.928    & 0.835   & 0.842    & 0.870   & 0.741   \\
LAFB \cite{LAFB}        & TCSVT24                 & 0.847   & 0.888   & 0.756  & 0.778   & 0.800   & 0.591   & 0.851    & 0.911    & 0.783   & 0.904    & 0.946    & 0.867   & 0.834    & 0.883   & 0.777   \\
SACNet \cite{SACNet}    & TMM24                   & 0.852   & 0.902   & 0.750  & 0.795   & 0.833   & 0.616   & 0.862    & 0.933    & 0.799   & 0.910    & 0.957    & 0.874   & 0.876    & 0.930   & 0.810   \\
PCNet \cite{PCNet}      & AAAI25                  & 0.871   & 0.911   & 0.808  & 0.819   & \textbf{0.862}   & 0.679   & 0.879    & 0.935    & 0.839   & 0.922    & 0.964    & 0.904   & 0.893    & 0.938   & 0.854   \\ \midrule
\rowcolor[HTML]{e6e6e6}
UMFNet                  & -                       & \textbf{0.890}   & \textbf{0.918}   & \textbf{0.836}  & \textbf{0.837}   & {0.855}   & \textbf{0.708}   & \textbf{0.914}    & \textbf{0.955}    & \textbf{0.887}   & \textbf{0.941}    & \textbf{0.972}    & \textbf{0.927}   & \textbf{0.908}    & \textbf{0.942}   & \textbf{0.870}   \\ \bottomrule[1.3pt]
\end{tabular}
}
\end{table*}

\noindent\textbf{Metrics.}
We employ three widely used metrics, including S-measure \cite{SM}, E-measure \cite{EM}, and weighted F-measure \cite{FWB}.  

\noindent\textbf{Training and Optimization.}
The proposed network is implemented using PyTorch and trained on 4 NVIDIA GTX3090 GPUs. The backbone is initialized with the Swin-B pre-trained model \cite{liu2021swin}, while the remaining parameters are randomly initialized. All input images are resized to $384 \times 384$. The Adam optimizer is adopted with a batch size of 64 and an initial learning rate of $5\times10^{-5}$, which is decreased by a factor of 10 every 100 epochs. The training process is conducted for a total of 200 epochs.

\subsection{Comparison with the State-of-the-Art Methods}
To demonstrate the effectiveness of the proposed method, we compare it with 12 state-of-the-art RGB-T SOD approaches, including MIDD \cite{MIDD}, CGFNet \cite{CGFNet}, SwinNet \cite{SwinNet}, TNet \cite{TNet}, DCNet \cite{DCNet}, HRTransNet \cite{HRTransNet}, MCFNet \cite{MCFNet}, LSNet \cite{LSNet}, CAVER \cite{CAVER}, LAFB \cite{LAFB}, SACNet \cite{SACNet}, and PCNet \cite{PCNet}. Notably, DCNet, SACNet, and PCNet are specifically designed for unaligned RGB-T SOD. All results are obtained either from the original papers or by reproducing the authors’ released code with default parameters.

\noindent\textbf{Quantitative Evaluation.} 
Table \ref{table_1} presents the quantitative comparison results of the proposed UMFNet on two unaligned datasets UVT20K and UVT2000 and three weakly aligned datasets un-VT5000, un-VT1000, and un-VT821. Compared with thirteen state-of-the-art methods, UMFNet achieves the best performance across all five datasets in three key evaluation metrics $S_{\alpha}$, $E_S$, and $F_{\beta}^{w}$, comprehensively demonstrating its strong adaptability and stability under various scenarios and alignment deviations.

Particularly on the most challenging unaligned dataset UVT20K, UMFNet achieves $S_{\alpha}$, $E_S$, and $F_{\beta}^{w}$ scores of 0.890, 0.918, and 0.836, respectively, surpassing the suboptimal method PCNet by 1.9\%, 0.7\%, and 2.8\%. This demonstrates its remarkable robustness under conditions lacking spatial consistency. Similarly, on the weakly aligned datasets un-VT5000 and un-VT1000, UMFNet attains $F_{\beta}^{w}$ scores of 0.882 and 0.925, showing significant improvements of 8.3\% and 5.1\% over SACNet, further verifying its superior generalization ability in handling structural misalignment and visual shift scenarios.

Table \ref{table_2} further presents the performance of UMFNet on three standard aligned datasets VT5000, VT1000, and VT821. The results indicate that UMFNet achieves overall superior performance compared with existing competing methods. In summary, whether on unaligned, weakly aligned, or standard aligned datasets, UMFNet demonstrates highly stable performance superiority.

\begin{figure*}[t!]
	\centering
	\includegraphics[width=0.95\linewidth]{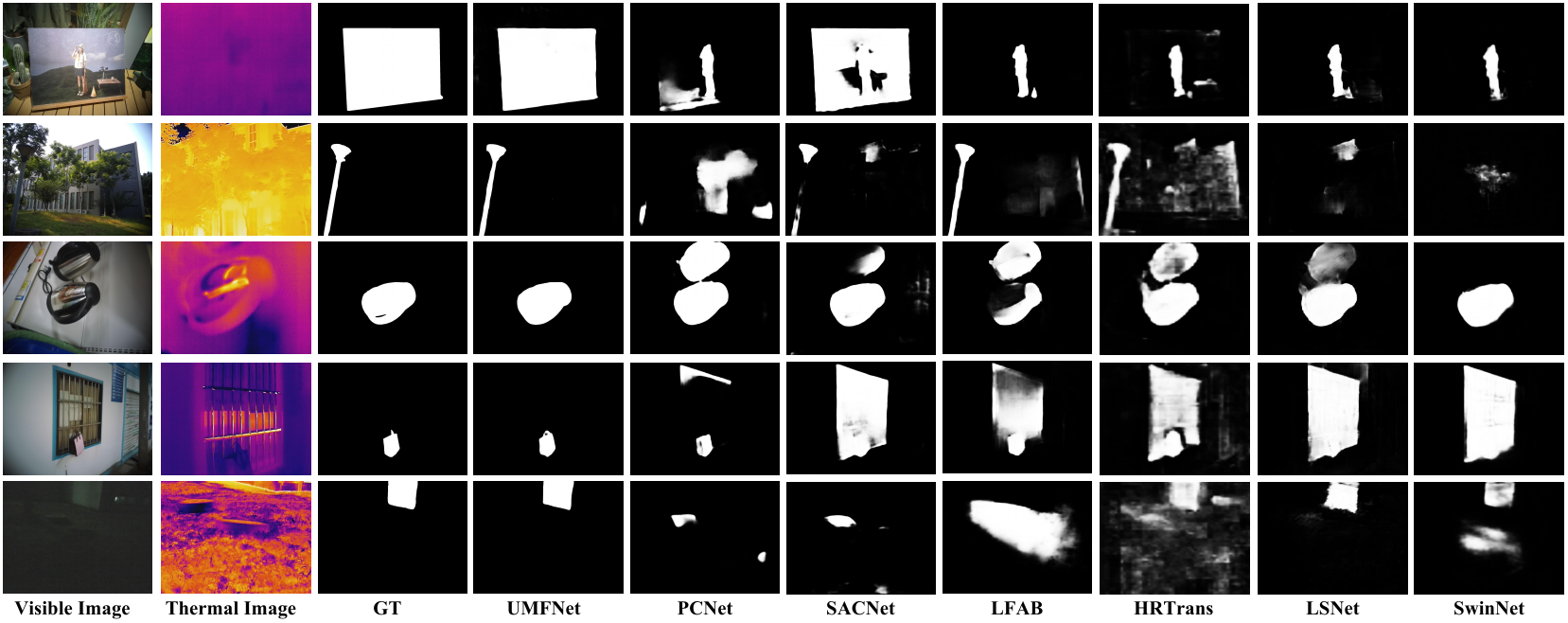}
	\caption{Visual comparisons with other state-of-the-art methods on the unaligned dataset UVT20K \cite{PCNet}, including false targets (Row 1), complex backgrounds (Row 2), multiple salient objects (Row 3), small objects (Row 4), and low illumination (Row 5).}
	\label{compared_SOD}
\end{figure*}

\begin{table}
\centering
\caption{Quantitative comparisons on three aligned datasets. The best results are marked in bold.}
\label{table_2}
\resizebox{\linewidth}{!}{
\begin{tabular}{c|c|ccc|ccc|ccc}
\toprule[1.3pt]
\multirow{2}{*}{Method} & \multirow{2}{*}{Source} & \multicolumn{3}{c|}{VT5000 \cite{VT5000}} & \multicolumn{3}{c|}{VT1000 \cite{VT1000}} & \multicolumn{3}{c}{VT821 \cite{VT821}} \\ \cmidrule(r){3-5} \cmidrule(r){6-8} \cmidrule(r){9-11}
                        &                         & $S_{\alpha} \uparrow $ &$E_{S} \uparrow $ &$F_{\beta}^{w} \uparrow $ & $S_{\alpha} \uparrow $ &$E_{S} \uparrow $ &$F_{\beta}^{w} \uparrow $         & $S_{\alpha} \uparrow $ &$E_{S} \uparrow $ &$F_{\beta}^{w} \uparrow $         \\ \midrule
MIDD \cite{MIDD}        & TIP21                   & 0.868    & 0.897    & 0.763   & 0.915    & 0.933    & 0.856   & 0.871    & 0.895   & 0.760   \\
CGFNet \cite{CGFNet}    & TCSVT21                 & 0.883    & 0.922    & 0.831   & 0.923    & 0.944    & 0.900   & 0.881    & 0.912   & 0.829   \\
SwinNet  \cite{SwinNet} & TCSVT21                 & 0.912    & 0.942    & 0.865   & 0.938    & 0.947    & 0.896   & 0.904    & 0.926   & 0.847   \\
TNet \cite{TNet}        & TMM22                   & 0.895    & 0.927    & 0.895   & 0.929    & 0.937    & 0.937   & 0.899    & 0.919   & 0.904   \\
DCNet \cite{DCNet}      & TIP22                   & 0.871    & 0.920    & 0.822   & 0.922    & 0.948    & 0.902   & 0.876    & 0.912   & 0.819   \\
HRTrans \cite{HRTransNet} & TCSVT22               & 0.912    & 0.945    & 0.871   & 0.938    & 0.945    & 0.900   & 0.906    & 0.929   & 0.853   \\
MCFNet \cite{MCFNet}    & AI23                    & 0.887    & 0.924    & 0.848   & 0.932    & 0.944    & 0.903   & 0.891    & 0.918   & 0.845   \\
LSNet \cite{LSNet}      & TIP23                   & 0.877    & 0.915    & 0.827   & 0.925    & 0.935    & 0.887   & 0.878    & 0.911   & 0.827   \\
LAFB \cite{LAFB}        & TCSVT24                 & 0.893    & 0.931    & 0.841   & 0.932    & 0.945    & 0.905   & 0.884    & 0.915   & 0.817   \\
SACNet \cite{SACNet}    & TMM24                   & 0.917    & 0.957    & 0.888   & 0.942    & 0.958    & 0.927   & 0.906    & 0.932   & 0.859   \\
PCNet \cite{PCNet}      & AAAI25                  & 0.920    & 0.958    & 0.891   & 0.943    & 0.973    & 0.926   & 0.915    & 0.945   & 0.873   \\ \midrule
\rowcolor[HTML]{e6e6e6}
UMFNet                  & -                       & \textbf{0.926}    & \textbf{0.963}    & \textbf{0.903}   & \textbf{0.951}    & \textbf{0.978}    & \textbf{0.940}   & \textbf{0.930}    & \textbf{0.960}   & \textbf{0.907}   \\ \bottomrule[1.3pt]
\end{tabular}
}
\end{table}

\noindent\textbf{Qualitative Evaluation.}
As shown in Fig. \ref{compared_SOD}, a qualitative comparison is conducted between UMFNet and several representative state-of-the-art methods on the unaligned dataset UVT20K under a variety of challenging scenes. The visual comparisons cover typical situations, including false targets (Row 1), complex backgrounds (Row 2), multi-object scenes (Row 3), small-object scenes (Row 4), and low-illumination conditions (Row 5). In the false-target scenario, thermal images almost fail to provide valid cues, while UMFNet accurately suppresses misleading regions. Under complex backgrounds, unaligned thermal modalities lack salient target information, while UMFNet effectively captures discriminative spatial–semantic features. In multi-object scenes, the correspondence between unaligned thermal and RGB images becomes ambiguous, but UMFNet maintains clear object boundaries and correct associations. For small-object scenes, unaligned thermal cues introduce distracting noise, whereas UMFNet preserves fine details with precise localization. Finally, under low-light conditions, the RGB modality suffers from severe semantic degradation and unreliable thermal guidance, but UMFNet still achieves robust and visually coherent saliency predictions, demonstrating its superior resilience to spatial misalignment and illumination variation.

\subsection{Ablation Studies}

\begin{table}
\centering
\caption{Quantitative comparisons on two unaligned datasets. The best results are marked in bold.}
\label{table_3}
\resizebox{\linewidth}{!}{
\begin{tabular}{c|c|ccc|ccc}
\toprule[1.3pt]
\multirow{2}{*}{} & \multirow{2}{*}{Method}
& \multicolumn{3}{c|}{UVT20K \cite{PCNet}}
& \multicolumn{3}{c}{UVT2000 \cite{SACNet}} \\
\cmidrule(r){3-5} \cmidrule(r){6-8}
& & $S_{\alpha} \uparrow$ & $E_S \uparrow$ & $F_{\beta}^{w} \uparrow$
& $S_{\alpha} \uparrow$ & $E_S \uparrow$ & $F_{\beta}^{w} \uparrow$ \\
\midrule
1 & baseline                  & 0.789 & 0.806 & 0.691 & 0.765 & 0.800 & 0.598 \\
2 & w/o CGM                   & 0.886 & 0.913 & 0.827 & 0.829 & 0.843 & 0.689 \\
3 & w/o UAM                   & 0.887 & 0.913 & 0.829 & 0.834 & 0.846 & 0.697 \\
4 & w/o $D_{\mathrm{KL}}$     & 0.879 & 0.905 & 0.816 & 0.826 & 0.839 & 0.681 \\
5 & w/o Conf                  & 0.883 & 0.909 & 0.821 & 0.819 & 0.825 & 0.668 \\
6 & w/o CAM                   & 0.881 & 0.907 & 0.816 & 0.816 & 0.824 & 0.661 \\
7 & w/o SAM                   & 0.885 & 0.909 & 0.823 & 0.821 & 0.830 & 0.673 \\
8 & w/o $\mathcal{L}_{\mathrm{bd}}$
                              & 0.880 & 0.910 & 0.818 & 0.821 & 0.834 & 0.675 \\
\midrule
\rowcolor[HTML]{e6e6e6}
9 & UMFNet
& \textbf{0.890} & \textbf{0.918} & \textbf{0.836}
& \textbf{0.837} & \textbf{0.855} & \textbf{0.708} \\
\bottomrule[1.3pt]
\end{tabular}
}
\end{table}

\subsubsection{Effectiveness of each component} 
To evaluate the contribution of each major component in UMFNet, we conduct ablation experiments on the UVT20K and UVT2000 datasets. We compare the complete model with several simplified variants. The baseline model, which removes both the UAM and CGM modules, represents a straightforward fusion approach without alignment or uncertainty modeling.
The variant “w/o UAM” retains CGM but disables the probabilistic alignment between modalities. In contrast, the variant “w/o CGM” uses aligned features but excludes the confidence-aware fusion strategy.
Among these, the baseline model exhibits the lowest performance, indicating that simple fusion is inadequate for handling unaligned RGB and thermal inputs. Introducing UAM leads to significant improvements in both the $F_\beta^w$ and $E_S$ metrics on both datasets. This demonstrates that the latent Gaussian representation with pixel-wise uncertainty effectively enhances cross-modal consistency.
When CGM is incorporated, the model’s performance improves further, particularly in scenarios involving unreliable or noisy thermal signals. CGM contributes by adaptively weighting the fusion process based on the estimated confidence of each modality.
The full UMFNet achieves optimal performance across all metrics, validating that UAM facilitates semantic alignment while CGM strengthens fusion robustness. Their synergy ensures accurate RGB-T SOD, particularly under challenging spatial misalignment and modality variations.

\begin{figure}[t!]
	\centering
	\includegraphics[width=\linewidth]{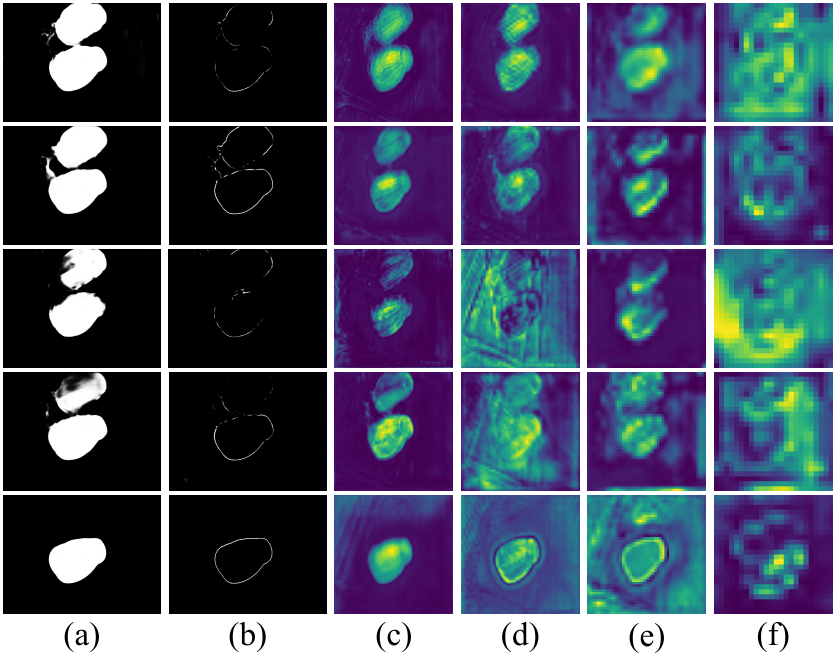}
	\caption{Feature visualization of multi-scale fusion configurations.
(a) Saliency prediction. (b) Boundary prediction. (c–f) Feature maps from the first to fourth fusion layers. From top to bottom: (1) all layers fused, (2) layers 2 to 4 fused, (3) layers 3 to 4 fused, (4) layers 1 to 3 fused, and (5) layers 1 to 2 fused.
}
	\label{Figure_map_vis}
\end{figure}

\begin{table}
\centering
\caption{Quantitative comparisons on two unaligned datasets. The best results are marked in bold.}
\label{table_4}
\resizebox{\linewidth}{!}{
\begin{tabular}{c|cccc|ccc|ccc}
\toprule[1.3pt]
\multirow{2}{*}{} & \multicolumn{4}{c|}{Fusion Layers}
& \multicolumn{3}{c|}{UVT20K \cite{PCNet}}
& \multicolumn{3}{c}{UVT2000 \cite{SACNet}} \\
\cmidrule(r){2-5} \cmidrule(r){6-8} \cmidrule(r){9-11}
& 1 & 2 & 3 & 4
& $S_{\alpha} \uparrow$ & $E_{S} \uparrow$ & $F_{\beta}^{w} \uparrow$
& $S_{\alpha} \uparrow$ & $E_{S} \uparrow$ & $F_{\beta}^{w} \uparrow$ \\
\midrule
1 & \checkmark & \checkmark & \checkmark & \checkmark
  & 0.868 & 0.903 & 0.792 & 0.820 & 0.846 & 0.662 \\
2 & & \checkmark & \checkmark & \checkmark
  & 0.856 & 0.889 & 0.768 & 0.797 & 0.824 & 0.633 \\
3 & & & \checkmark & \checkmark
  & 0.777 & 0.810 & 0.653 & 0.744 & 0.773 & 0.557 \\
4 & \checkmark & \checkmark & \checkmark &
  & 0.880 & 0.912 & 0.811 & 0.816 & 0.829 & 0.652 \\
\midrule
\rowcolor[HTML]{e6e6e6}
5 & \checkmark & \checkmark & &
  & \textbf{0.890} & \textbf{0.918} & \textbf{0.836}
  & \textbf{0.837} & \textbf{0.855} & \textbf{0.708} \\
\bottomrule[1.3pt]
\end{tabular}
}
\end{table}

\subsubsection{UAM and CGM Analysis} 
To further evaluate the contributions of specific components in UMFNet, we conduct additional ablation studies focusing on UAM and CGM, as shown in Table \ref{table_3}. Removing the KL divergence regularization from UAM (“w/o $D_{\mathrm{KL}}$”) leads to a clear performance drop, suggesting that distribution-level constraints are essential for stabilizing latent representations and avoiding overconfident activations. Disabling the confidence prior in CGM (“w/o Conf”) also reduces robustness, as the model becomes less effective at suppressing noise in uncertain regions. In addition, removing the channel-aware modulation (“w/o CAM”) weakens semantic discrimination across feature channels, while removing the spatial-aware modulation (“w/o SAM”) reduces spatial precision in localization. These results indicate that both components play distinct but complementary roles in enhancing the fusion process. Finally, eliminating the boundary loss supervision (“w/o $\mathcal{L}_{\mathrm{bd}}$”) leads to less accurate object contours, confirming the importance of structural guidance for refining segmentation quality.

\subsubsection{Multi-scale Fusion Analysis} 
We conduct an ablation study to examine the impact of inserting UAM and CGM at different feature levels within the encoder-decoder hierarchy. As shown in Table~\ref{table_4}, inserting UAM and CGM into shallow fusion layers achieves the best results. Shallow features contain more heterogeneous modality information, making early alignment more effective for reducing cross-modal discrepancies. In contrast, deep features are semantically consistent across modalities and thus require less alignment. This demonstrates that shallow-scale fusion better supports efficient RGB-T feature integration.
Furthermore, the visualizations in Fig.~\ref{Figure_map_vis} present feature responses from the first to the fourth fusion layers under various insertion configurations, demonstrating how shallow-layer fusion effectively enhances structural consistency and preserves fine-grained boundary details.

\subsubsection{Performance Analysis}

We evaluate the computational efficiency of UMFNet against the baseline and other methods, as reported in Table~\ref{table_Speed}. UMFNet achieves an excellent trade-off between accuracy and efficiency, requiring 126.10 GFLOPs, 217.60M parameters, and running at 22.16 FPS.
In comparison, PCNet~\cite{PCNet} and SACNet~\cite{SACNet} are considerably more computationally demanding, with PCNet operating at only 11.31 FPS, while SACNet, despite a similar runtime of 22.85 FPS, consumes significantly more FLOPs and parameters.
The ablation variants, “w/o UAM” and “w/o CGM,” show that removing either module leads to only marginal differences in computational complexity but slightly reduces inference speed and overall performance. This demonstrates that both modules enhance feature fusion effectiveness while introducing minimal computational overhead.

\begin{table}[t!]
\centering
\caption{Performance and speed analysis of the proposed method. }
\label{table_Speed}
\resizebox{0.9\linewidth}{!}{
\begin{tabular}{c|c|ccc}
\toprule[1.3pt]
Type         &Methods  & GFLOPs & Params (M) &    FPS \\ \midrule
1 & baseline       & 126.38  & 213.18      & 24.76   \\ 
2 & w/o UAM        & 125.68  & 217.52      & 24.01     \\ 
3 & w/o CGM        & 125.42      & 217.17         & 21.51     \\ \midrule
4 & PCNet \cite{PCNet}       & 148.36  & 291.75      & 11.31     \\ 
5 & SACNet \cite{SACNet}     & 143.33  & 300.12     & 22.85   \\ \midrule
\rowcolor[HTML]{e6e6e6}
6 & UMFNet                   & 126.10  & 217.60      & 22.16   \\ \bottomrule[1.3pt]
\end{tabular}
}
\end{table}

\section{Conclusion}
This paper introduces a novel UMFNet for unaligned RGB-T SOD that addresses the challenges of cross-modal spatial misalignment and unreliable feature fusion. Instead of relying on explicit geometric registration, UMFNet reformulates the alignment problem as uncertainty-aware representation learning within a probabilistic feature space, enabling more robust and adaptive fusion across modalities. The proposed UAM models local pixel-wise features as Gaussian latent distributions to estimate cross-modal consistency and mitigate feature distortion caused by misalignment. In addition, the CGM mechanism employs confidence maps derived from uncertainty estimation to adaptively regulate infrared–RGB fusion, enhancing salient representations in reliable regions while suppressing noise in uncertain areas. Therefore, UMFNet achieves alignment-free cross-modal consistency and adaptive fusion, delivering accurate and stable saliency detection with strong robustness and generalization on both aligned and unaligned RGB-T datasets.
\section{Acknowledgement}
\label{sec:acknowledgement}
This work was supported by National Natural Science Foundation of China (NSFC) (62272342 and T2422015), Natural Science Foundation of Tianjin Municipality (CN) (23JCJQJC00070), Tianjin Municipal Science and Technology Program (CN) (24PTLYHZ00320).
{
    \small
    \bibliographystyle{ieeenat_fullname}
    \bibliography{main}
}


\end{document}